\documentclass[conference]{IEEEtran}
\IEEEoverridecommandlockouts
\usepackage{times}
\usepackage[numbers]{natbib}
\usepackage{multicol}
\usepackage{graphicx}
\usepackage{capt-of}
\usepackage{float}
\usepackage{amsmath,amssymb}
\usepackage{booktabs}
\usepackage{multirow}
\usepackage{lipsum} 
\usepackage[bookmarks=true]{hyperref}
\usepackage{xcolor}

\begin{document}

\title{TrackMotif: Compositional Generalization for \\ Visual Navigation on Nano-Quadrotors}

\author{Ege Yuceel$^{*}$, Abhishek Pai$^{*}$, Teodor Tchalakov, and Sayan Mitra\thanks{$^{*}$Equal contribution.}\thanks{Ege Yuceel, Abhishek Pai, Teodor Tchalakov and Sayan Mitra are with the Department of Electrical and Computer Engineering, University of Illinois at Urbana-Champaign {\tt\small \{eyceel2, avpai4, ttcha2, mitras\}@illinois.edu}}}

\maketitle

\begin{abstract}
Quadrotor policies today fly gate tracks at the level of human champions. Flying a new track, however, still requires either retraining or access to the drone's actual velocity and attitude, which in real flights usually come from motion capture. We address the problem of flying unseen gate tracks without any estimate of the drone's state. Our policy makes observations only via an onboard monocular camera and a gyroscope, and runs within the compute budget of a nano-quadrotor. Our key hypothesis is that training on a fixed family of primitives, short sequences of two or three gates, may be enough to fly any track composed of primitives from the same family. This is possible because a policy that sees only the next few gates receives roughly the same input on a primitive as on the matching segment of the full track, modulo changes in the environment. Building on this idea, we present TrackMotif, a framework for generalizable visual navigation in which a vision-based policy learns maneuvers on primitives. During flight, the policy composes these maneuvers to fly full tracks, guided by the given track layout and a learned switch that advances to the next gate once the current one is passed. TrackMotif achieves a 100\% success rate (190/190 gates) over 40 trials on all unseen tracks at speeds of up to 2.8\,m/s in real flights on a nano-quadrotor, while running entirely onboard. We also probe the limits of this generalization in simulation, tracing failures to out-of-distribution segments and indistinguishable states.
\end{abstract}

\IEEEpeerreviewmaketitle
\section{Introduction}

Visual navigation asks a robot to reach a sequence of landmarks using an onboard camera and a map, but without access to global coordinates. We study this problem for a quadrotor which has to fly through a track defined by a sequence of gates, with the goal of designing policies that generalize to unseen tracks. We refer to this as the \emph{generalizable visual navigation problem}. Several existing approaches address this problem, but each requires state information, additional sensors or assumptions about the track: (a)~Policies that generalize to new tracks by training on diverse full tracks observe the full state of the drone~\cite{song2021autonomous,wang2025environment,green2026bridging}, which in real flights comes from motion capture, and nano-quadrotor systems estimate the drone's pose onboard~\cite{li2020visual}. (b)~Vision-based policies combine camera or depth images with velocity and attitude estimates~\cite{green2026bridging,yu2025mastering}, and a map-free nano-quadrotor system adds an optical-flow sensor~\cite{scarciglia2025mapfree}. (c)~Other policies assume that the next gate is always in view~\cite{miao2026falcongym2} or are trained for a single track~\cite{geles2024pixels}. Section~\ref{sec:related} discusses these and other related works in more detail. To the best of our knowledge, the generalizable visual navigation problem remains open for policies that fly unseen tracks without state estimates.

The number of tracks grows combinatorially with the number of gates, and therefore generalizing across tracks by training on full tracks can be costly. A policy that sees only the next few gates, however, takes on a track piece by piece, and the same piece can appear in many tracks. Training on such pieces might therefore be enough. In this work, we hypothesize that a vision-based policy trained only on short gate sequences can fly any unseen track composed of them. This holds as long as each segment of the track lies within the training distribution of these gate sequences, and the gates are segmented accurately and each gate passage is detected. We test this hypothesis on a Crazyflie 2.1 Brushless nano-quadrotor with an AI-deck, which has a few hundred kilobytes of memory and about 50 times less power than the onboard computers of comparatively larger drones~\cite{palossi2019dronet}.

\begin{figure*}[t]
  \centering
  \includegraphics[width=\textwidth]{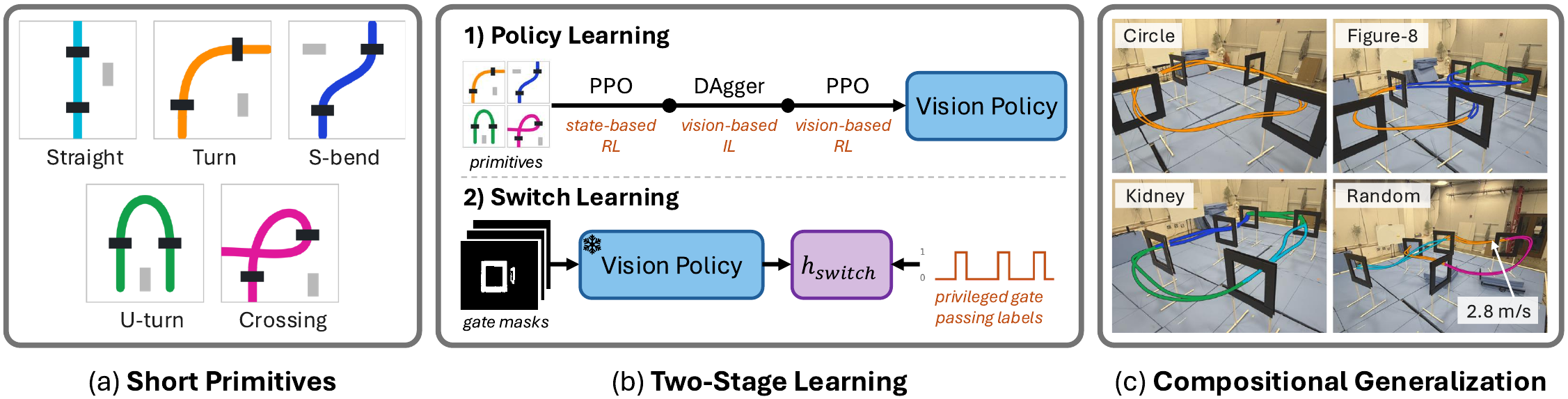}
\caption{TrackMotif training pipeline. (a)~The policy is trained only on primitives of two or three gates, with distractor gates (gray) placed around them. (b)~Two-stage learning: In the first stage, a state-based teacher is trained with RL, and the vision policy then imitates it and is fine-tuned with RL, while privileged gate switching shifts the gate queue. In the second stage, the switch head $h_{switch}$ is trained on the frozen vision policy while flying through primitives in simulation with privileged gate-passing labels. (c)~The policy generalizes to unseen full tracks, flown on hardware.}
  \label{fig:training}
\end{figure*}

\begin{figure*}[t]
  \centering
  \includegraphics[width=0.98\textwidth]{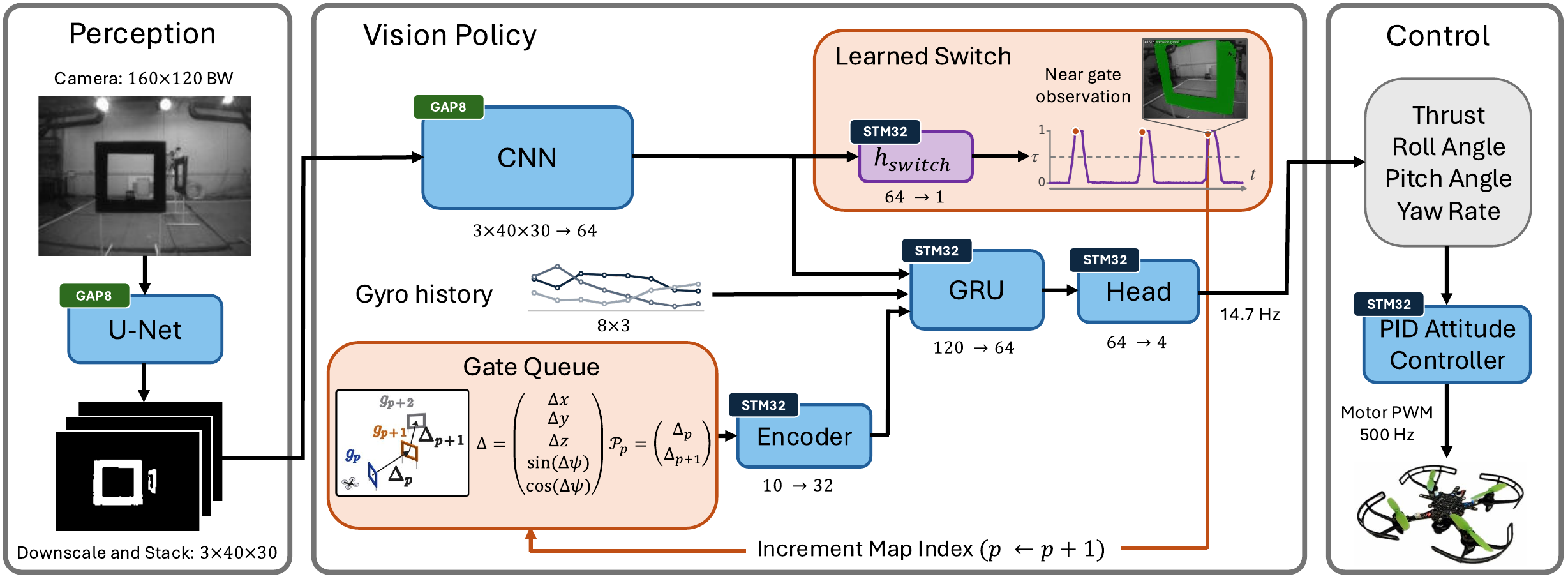}
\caption{TrackMotif's onboard pipeline. A U-Net on the GAP8 segments each camera frame, and the last three masks are downscaled to $3\times40\times30$. A CNN encodes these masks, and a GRU combines the encoding with the gyroscope history and the encoded primitive $\mathcal{P}_p = (\Delta_p, \Delta_{p+1})$. The head outputs the command $a_t$ at 14.7\,Hz, which the flight controller's PID attitude controller tracks at 500\,Hz. Once the switch output exceeds the threshold $\tau$, the passed gate is dequeued and $p$ is incremented.}
  \label{fig:system}
\end{figure*}

We present TrackMotif, a framework for training visual navigation policies that generalize to unseen gate tracks. The visual policy is a recurrent network that requires no estimate of the drone's state (Fig.~\ref{fig:system}). It observes the segmented gate masks from a perception module and body rates from the gyroscope, and relies on its recurrent state when no gate is in view. It is also given a \emph{gate queue} of remaining gates and observes the relative poses, 3D position and yaw, of the three gates at its front. To dequeue a gate, the drone has to know when it passes the gate, which without a state estimate it cannot tell from its position. A gate dequeued too early or too late leaves the wrong gates at the front of the queue, potentially sending the policy towards the wrong target. We therefore design a learned gate switch, a small head on the policy's frozen image encoder that detects each gate passage from the camera and dequeues the passed gate. The policy learns maneuvers on short gate sequences and composes them to fly full tracks, guided by the gate queue and the gate switch. We refer to these short gate sequences as \emph{primitives}, sequences of two or three gates such as a turn, an S-bend or a U-turn (Fig.~\ref{fig:training}). Provided that the perception module segments the gates accurately and the switch correctly detects each gate passage, the policy should generalize to any unseen track whose primitives lie within its training distribution.

Our framework also helps to draw the boundaries of where a policy can reasonably be expected to work or fail (Fig.~\ref{fig:failures}). We identify two ways in which the composition may break down. First, a segment of the track may lie outside the distribution of primitives used in training. Second, two different states of the quadrotor may be \emph{indistinguishable} to the policy, that is, their history of observation is similar enough that the policy mistakes one state for another that requires a different control action. For example, when another gate stands in front of the target or when two different gates stand too close together.

In summary, this paper makes three contributions:
\begin{enumerate}
    \item A framework for creating generalizable visual navigation
    policies that require no explicit state estimation, using online composition and switching of primitives.
    \item The first learned policy to fly unseen gate tracks without state estimates, running entirely onboard a nano-quadrotor. It completes all unseen tracks in real flights at up to 2.8\,m/s and achieves the highest success rate among vision-based methods in simulation.
    \item A preliminary study of the boundary of generalizability, showing that failures arise from states that are indistinguishable to the policy but call for different actions, or from track segments outside the training distribution of primitives.
\end{enumerate}

\section{Problem Setup}
\label{sec:problem}
We consider a quadrotor that must fly through a track of $N$ identical gates, passing each gate without collision. Each gate has a pose $g_i$, the position of its center and its yaw in the world frame. At each step $t$, the policy receives a grayscale image $I_t$ from a forward-facing camera and the body rates $\omega_t$ from the gyroscope. It outputs the command $a_t = (f_t, \phi_t, \theta_t, \dot{\psi}_t)$, consisting of the collective thrust $f_t$, the roll and pitch angles $\phi_t$ and $\theta_t$ respectively, and the yaw rate $\dot{\psi}_t$, which an onboard attitude controller tracks.

The track is an ordered list $\mathcal{T} = (g_1, \dots, g_N)$. The policy receives $\mathcal{T}$ as the relative poses of consecutive gates. The relative pose $\Delta_i$ of $g_i$ and $g_{i+1}$ contains the position of $g_{i+1}$ in the frame of $g_i$ and the cosine and sine of their yaw difference. We define the primitive at gate $g_p$ as $\mathcal{P}_p = (\Delta_p, \Delta_{p+1})$, which reaches up to gate $g_{p+2}$. Consecutive primitives $\mathcal{P}_p$ and $\mathcal{P}_{p+1}$ overlap in $\Delta_{p+1}$, so their chain $\mathcal{P}_1$, \dots, $\mathcal{P}_N$ determines $\mathcal{T}$ up to the pose of $g_1$. We assume the quadrotor starts close to $g_1$ with the gate in view. If $p$ is the next gate, the policy receives only $\mathcal{P}_p$, and we seek a policy $\pi$ with $a_t = \pi(I_{0:t}, \omega_{0:t}, \mathcal{P}_p)$ that passes all gates in $\mathcal{T}$.
\section{The TrackMotif Framework}
\label{sec:method}
Fig.~\ref{fig:system} gives an overview of TrackMotif. The perception module segments each camera image into gate masks. Within the vision policy, a Convolutional Neural Network (CNN) encodes the last three masks, and a gate encoder embeds the gate queue. A Gated Recurrent Unit (GRU) combines these two encodings with the gyroscope history, and a head maps the GRU output to attitude commands. A learned switch reads the CNN features and dequeues the current gate once the drone passes it. The attitude controller of the drone then tracks these commands.

\subsection{Training Only on Primitives}
\label{sec:training}
We train the policy on primitives, short sequences of two or three gates that require maneuvers such as a turn, an S-bend or a U-turn (see Fig.~\ref{fig:training}). We sample the relative poses of consecutive gates in each primitive from fixed ranges of position and yaw, and call a track \emph{in distribution} if each of its primitives lies within these ranges. We also place distractor gates around the primitives to make the policy robust to gates that are visible but not next in the sequence. Since the drone is rarely at rest when it moves from one primitive to the next, we start most training episodes with a randomized initial velocity.

On these primitives, the vision policy observes only the gate masks, the gyroscope readings and the gate queue. If we train the vision policy with reinforcement learning alone, learning from such partial observations can be slow. Inspired by~\cite{xing2024bootstrapping}, we bootstrap its training with imitation learning. We first train a teacher policy that observes the true state on the same primitives, and the vision policy then imitates the teacher using the DAgger algorithm
~\cite{ross2011reduction}.
Lastly, we refine the vision policy with PPO
~\cite{schulman2017proximal}
for 260 million simulation steps. During this refinement, a curriculum makes the task progressively harder, from passing the gates cleanly at moderate speed to flying faster on more varied primitives. Similar to \cite{geles2024pixels}, the reward is a sum of terms,
{\allowdisplaybreaks
\begin{align}
  r_t &= r^{\text{prog}}_t + r^{\text{perc}}_t + r^{\text{cmd}}_t + r^{\text{speed}}_t + r^{\text{gate}}_t + r^{\text{col}}_t, \\
  r^{\text{prog}}_t &= \lambda_1 (d_{t-1} - d_t), \qquad r^{\text{perc}}_t = \lambda_2 \exp(-\delta_t^4), \nonumber\\
  r^{\text{cmd}}_t &= -\lambda_3 \lVert a_t \rVert - \lambda_4 \lVert a_t - a_{t-1} \rVert^2, \nonumber\\
  r^{\text{speed}}_t &= -\lambda_5 \max(0, \lVert v_t \rVert - v_{\max})^2 - \lambda_6, \nonumber\\
  r^{\text{gate}}_t &= 1 - \lambda_7 \epsilon_t, \qquad r^{\text{col}}_t = -\lambda_8. \nonumber
\end{align}
}

Here $d_t$ is the distance to the center of the next gate, $\delta_t$ the angle between the camera axis and the direction to that gate, $a_t$ the action, $v_t$ the velocity and $\epsilon_t$ the distance of the crossing point from the gate center. $r^{\text{prog}}_t$ and $r^{\text{perc}}_t$ reward progress toward the next gate and keeping it in view. $r^{\text{gate}}_t$ rewards each gate passage by how close it is to the gate center, and $r^{\text{col}}_t$ penalizes a collision with the gate frame. In addition to the terms of prior work~\cite{geles2024pixels}, $r^{\text{speed}}_t$ penalizes speeds above $v_{\max}$. Together with $r^{\text{cmd}}_t$, which penalizes large and abrupt commands, this keeps the flight within the limited thrust and control authority of the nano-quadrotor.

We train the policy on gate masks drawn directly from the gate geometry, by projecting each gate into the camera and rasterizing it at the policy's lower resolution. This is cheaper than rendering a full image with Gaussian splatting and lets us simulate thousands of drones in parallel when training the vision policy.

To reduce the sim-to-real gap, we identify the attitude response, the delays and the camera latency of the drone by comparing onboard flight measurements with motion capture. To make the policy robust to segmentation errors, we randomly thicken the masks, and add false-positive regions or remove parts of the mask in some frames.

\subsection{Recurrent Policy with a Learned Gate Switch}
\label{sec:policy}

The vision policy consists of a CNN that encodes the last three masks ($3\times40\times30$) into $\mathbb{R}^{64}$ and a gate encoder that maps a primitive $\mathcal{P}_p \in \mathbb{R}^{10}$ to $\mathbb{R}^{32}$. The policy also averages the gyroscope readings since the previous frame into eight time bins, giving a vector in $\mathbb{R}^{24}$. A GRU with a hidden state in $\mathbb{R}^{64}$ combines these inputs, and a head maps the GRU output to the command $a_t \in \mathbb{R}^4$. The full policy has only 65k parameters (CNN 25k, GRU 36k, head 4k, gate encoder under 400), small enough to run onboard.

We train a switch head with only 1k parameters. We freeze the vision policy, fly it through the primitives in simulation, and label each frame by whether the drone is within a window of about half a meter before the gate plane (Appendix~\ref{app:switch}). The switch head is trained on these labels on top of the policy's image encoder, and onboard it dequeues the current gate when its predicted probability of being in this window exceeds a threshold $\tau$.

\begin{figure}[h]
  \centering
  \includegraphics[width=0.72\columnwidth]{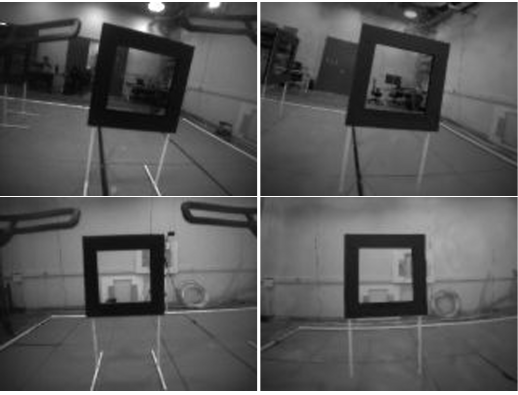}
  \caption{Real onboard camera images (left) and simulated images rendered from the Gaussian splatting reconstruction at the same camera poses (right).}
  \label{fig:real_sim}
\end{figure}

\begin{figure*}[t]
  \centering
  \includegraphics[width=\textwidth]{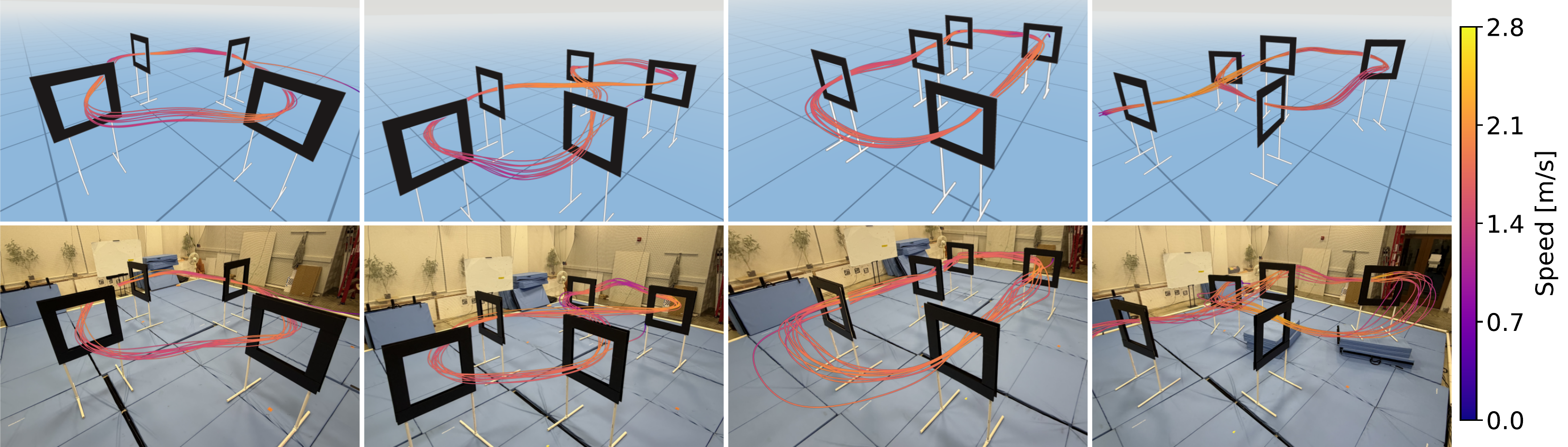}
    \caption{Simulated (top) and real (bottom) flights on the four unseen test tracks: Circle, Figure-8, Kidney and Random (from left to right). Color shows speed from slow (purple) to fast (yellow). Ten laps on each closed track and ten passes on the open Random course.}
  \label{fig:trajectories}
\end{figure*}
\subsection{Gaussian Splatting Simulator and Gate Segmentation}
\label{sec:segmentation}

The perception module is a segmentation model that produces binary masks of each gate in the camera frame, trained on images rendered from a Gaussian splatting (GS) simulator. We build this simulator starting from a GS reconstruction of our flying arena, which contains a single gate. Following FalconGym 2.0's editable GS framework~\cite{miao2026falcongym2}, we copy and move this gate to create different track configurations. We use a fisheye lens model matched to the onboard camera intrinsics and apply blur, a camera response function and vignetting fitted to frames from real flights, so that rendered images closely match those of the onboard camera (Fig.~\ref{fig:real_sim}). Since we can set the pose of each gate in simulation, each image comes with an exact mask. We adopt a U-Net architecture with 50k parameters and further fine-tune it on real images of the gates, whose labels we obtain from the motion-capture poses of the drone and each gate.

\subsection{Fully Onboard Deployment}
\label{sec:deployment}
The Crazyflie Brushless 2.1 carries two processors, the GAP8 on its AI-deck (512\,kB of L2 memory)~\cite{palossi2019dronet} and the STM32 microcontroller of its flight controller (168\,MHz, 192\,kB of RAM). We quantize the gate segmentation network and the convolutional layers of the policy to 8 bits and run them on the GAP8, which sends only the mask embedding to the STM32. The STM32 runs the remaining layers of the policy and passes the setpoints to the firmware's attitude controller. The full policy runs at 14.7\,Hz.

\section{Experiments}
\label{sec:experiments}

We test our hypothesis that a policy trained only on primitives can fly unseen tracks in three steps. We first evaluate the policy on four unseen test tracks in simulation and in real flights, and compare it against three baselines. We then test whether the composition holds over a long horizon, on a track of 100 consecutive gate passes. Finally, we study what the recurrent memory contributes in blind turns. Throughout, we report the success rate (SR), the number of gates passed divided by the total number of gates, and the mean speed. A run fails when the drone hits a gate frame, leaves the arena, or misses or passes the wrong gate. On the closed test tracks in simulation, a failure loses the rest of that lap, and the drone restarts for the remaining laps. On the long-horizon track and in real flights, the flight ends and all remaining gates count as failures.

\subsection{Generalization to Unseen Tracks}
\label{sec:unseen}

We first fly four test tracks that the policy has not seen in training, namely Circle, Figure-8, Kidney, and Random (Fig.~\ref{fig:trajectories}). The first three are flat, while Random is an open circuit of gates of varying heights. In simulation, each method flies 10 laps on each track with 10 random seeds. In real flights in our 5\,m\,$\times$\,6\,m\,$\times$\,2.6\,m arena, our policy flies 10 laps on each track. Our policy completes all 400 trials in simulation and all 40 in real flights, at 1.63 to 1.73\,m/s and 1.70 to 1.83\,m/s, respectively (Table~\ref{tab:results}).

We compare against three baselines. The method in \cite{green2026bridging} is fully state-based. It observes the true state of the drone and the relative positions of the next gates, and is trained on a wide range of full tracks. We use it as a state-based oracle. Its vision-based counterpart from the same work is also trained on full tracks. It indicates the order of the gates in the image through their brightness and in addition receives the ground truth attitude and velocity of the drone. The method in \cite{scarciglia2025mapfree} detects the gate corners and passes each gate with image-based visual servoing (IBVS), relying on optical-flow odometry while no gate is in view. In simulation, we emulate their optical-flow sensor as drifting odometry, with noise tuned to reproduce their reported results on their two-gate track. On hardware, we fly only the state-based oracle and our policy, since the vision-based baselines either require an additional optical-flow sensor~\cite{scarciglia2025mapfree} or have been evaluated only in simulation~\cite{green2026bridging}.

\begin{table}[t]
  \centering
  \caption{Success rate (SR, \%) and mean speed (m/s) on unseen test tracks. Best vision-based results in bold, oracle underlined.}
  \label{tab:results}
  \footnotesize
  \setlength{\tabcolsep}{2.0pt}
  \begin{tabular}{l cc cc cc cc}
    \toprule
    & \multicolumn{2}{c}{Circle} & \multicolumn{2}{c}{Figure-8} & \multicolumn{2}{c}{Kidney} & \multicolumn{2}{c}{Random} \\
    \cmidrule(lr){2-3} \cmidrule(lr){4-5} \cmidrule(lr){6-7} \cmidrule(lr){8-9}
    Method & SR & Speed & SR & Speed & SR & Speed & SR & Speed \\
    \midrule
    \multicolumn{9}{l}{\emph{Simulation}} \\
    \underline{Oracle}~\cite{green2026bridging} & \underline{100\%} & \underline{2.03} & \underline{100\%} & \underline{2.00} & \underline{100\%} & \underline{2.02} & \underline{100\%} & \underline{2.02} \\
    Ours & \textbf{100\%} & 1.63 & \textbf{100\%} & 1.68 & \textbf{100\%} & 1.66 & \textbf{100\%} & 1.73 \\
    Green~\cite{green2026bridging} & \textbf{100\%} & \textbf{2.04} & 92.0\% & \textbf{1.76} & 99.6\% & \textbf{1.94} & \textbf{100\%} & \textbf{1.98} \\
    Scarciglia~\cite{scarciglia2025mapfree} & \textbf{100\%} & 0.35 & 99.2\% & 0.36 & 96.8\% & 0.39 & 89.8\% & 0.39 \\
    \midrule
    \multicolumn{9}{l}{\emph{Real world}} \\
    \underline{Oracle}~\cite{green2026bridging} & \underline{100\%} & \underline{2.07} & \underline{100\%} & \underline{2.05} & \underline{100\%} & \underline{2.00} & \underline{100\%} & \underline{2.16} \\
    Ours & \textbf{100\%} & \textbf{1.70} & \textbf{100\%} & \textbf{1.71} & \textbf{100\%} & \textbf{1.77} & \textbf{100\%} & \textbf{1.83} \\
    \bottomrule
  \end{tabular}
\end{table}

\begin{figure*}[t]
  \centering
  \includegraphics[width=\textwidth]{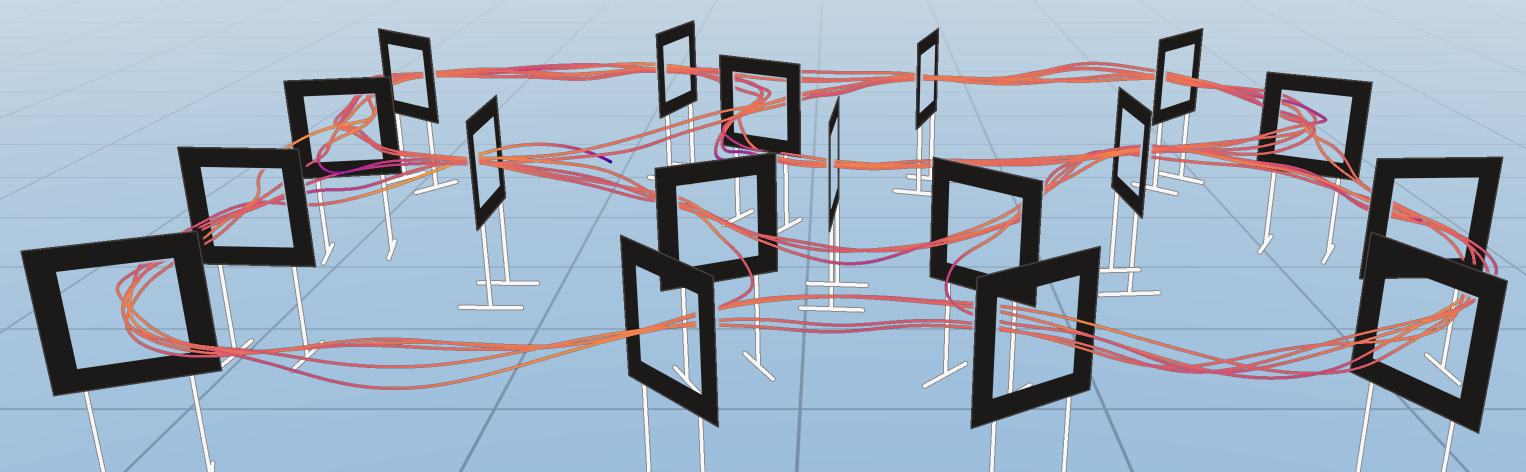}
  \caption{Simulated flight of our policy on the unseen long-horizon track: 100 consecutive passes through 18 gates in one flight without reset, with most gates passed several times and some in both directions. Trained only on primitives of two or three gates, the policy completes all 100 passes. Color shows speed from slow (purple) to fast (yellow).}
  \label{fig:demo100}
\end{figure*}

\textit{Blind Turns:}
Green et al.~\cite{green2026bridging} propose the closest vision-based method that generalizes to unseen tracks. On the Figure-8 and Kidney tracks, their policy sometimes turns the wrong way after a gate and exits the arena (Table~\ref{tab:results}). We attribute these failures to blind turns, in which the next gate is not in view and the policy commits to the wrong direction, while our policy completes these turns. Their policy flies faster than ours, but it receives the true attitude and velocity from the simulator, while ours relies only on camera and noisy gyroscope readings.

\textit{Continuous Flight Through Gates:}
Scarciglia et al.~\cite{scarciglia2025mapfree} also fly between gates without global state estimation, but their method stops the drone in front of each gate, passes it with IBVS, and flies the blind turn to the next gate using optical-flow odometry. Most of their failures happen in these blind turns, where odometry drift carries the drone out of the arena. Our policy instead flies smoothly and about four to five times faster on average (Table~\ref{tab:results}), and peaks at 2.8\,m/s in real flights compared to the 1.9\,m/s they report.

\subsection{Composition Over Long Horizons}
\label{sec:long_horizon}
The test tracks are short, so we also fly a long-horizon track of 18 gates. Each flight passes 100 gates in a row (Fig.~\ref{fig:demo100}). We run 30 flights per method. Each flight starts from a different pose in front of the first gate and uses a different noise seed. We report the number of flights that pass all 100 gates, the success rate and the mean speed (Table~\ref{tab:big100}). The vision-based baseline of~\cite{green2026bridging} encodes the gate order by spreading brightness levels evenly over all gates of the track. Its training tracks have four or five gates, so consecutive gates differ by 20 to 25\% in brightness. On the 18-gate track, they would differ by only 5\%. We therefore draw only the next five gates in its input image, so that their brightness differs as in its training.

The results suggest that the composition of primitives also holds over a long horizon. Our policy completes 29 of the 30 flights, with a success rate of 98.8\% at a mean speed of 1.67\,m/s. In the remaining flight, it collides with a gate frame after the 65th gate. The state-based oracle completes every flight.

The baselines fail for different reasons. The vision-based policy of~\cite{green2026bridging} flies faster, at 2.02\,m/s, but completes only 21 of the 30 flights. Eight of its nine failures occur at one turn, where the drone overshoots and then flies back into the gate it has just passed or, in two flights, leaves the arena. The method of~\cite{scarciglia2025mapfree} completes no flight. It steers toward whichever gate its detector finds and cannot tell whether that gate is the next one on the track. On the short test tracks this rarely matters, but several gates are often in view on this track, and in 26 of its 30 flights it flies through a wrong gate, 25 times at the same turn after the 24th gate. Given the true corners of the next gate, it no longer flies through a wrong gate, but it still completes only 1 of 30 flights, with a success rate of 30.4\%. In 26 of the 29 failed flights it collides with a gate frame.

\begin{table}[H]
  \centering
  \caption{Success rate (SR, \%) and mean speed (m/s) on the long-horizon track.}
  \label{tab:big100}
  \footnotesize
  \setlength{\tabcolsep}{10pt}
  \begin{tabular}{l c c c}
    \toprule
    Method & Flights & SR & Speed \\
    \midrule
    \underline{Oracle}~\cite{green2026bridging} & \underline{30/30} & \underline{100\%} & \underline{2.02} \\
    Ours & \textbf{29/30} & \textbf{98.8\%} & 1.67 \\
    Green~\cite{green2026bridging} & 21/30 & 90.6\% & \textbf{2.02} \\
    Scarciglia~\cite{scarciglia2025mapfree} & 0/30 & 23.9\% & 0.34 \\
    \bottomrule
  \end{tabular}
\end{table}

\begin{figure*}[t]
  \centering
  \includegraphics[width=\textwidth]{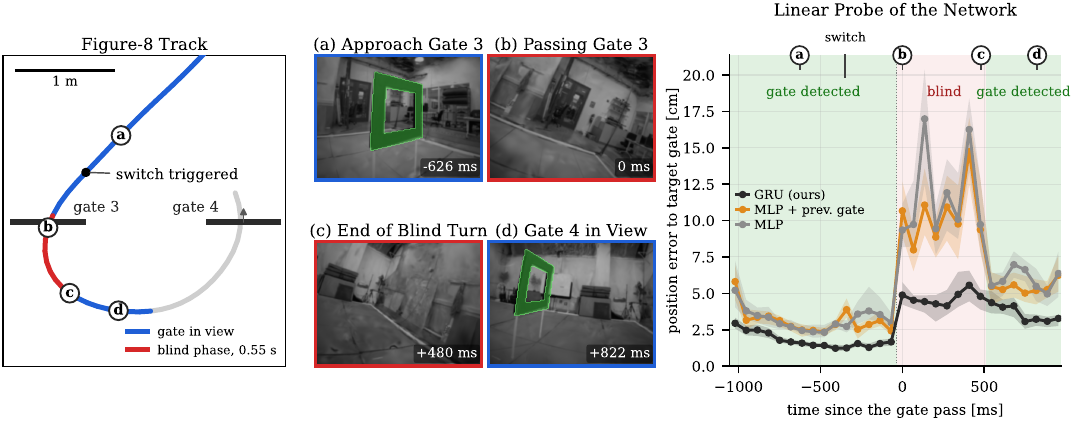}
  \caption{Position information in the network state during a blind turn, in simulation. Left: top view of one flight of our policy through the U-turn from gate~3 to gate~4 of the Figure-8 track. The path is red in the blind phase: for 0.55\,s after passing gate~3, the next gate is not in view. Middle: onboard views at (a)--(d) with the gate mask in green. Right: error of a linear probe that predicts the drone's position from the network's internal state, relative to gate~3 before the pass and to gate~4 after it. All three networks receive the same inputs, recorded on 600 passes of this turn by our policy. Lines show the mean over ten sets of flights and bands the range. While blind, the GRU error is 4--6\,cm and the MLP errors are 8--17\,cm.}
  \label{fig:blind_turn}
\end{figure*}

\subsection{Role of Memory}
\label{sec:memory}

\textit{Does the policy need memory?}
On many turns of the test tracks, the next gate is not in view for a short time after a pass, and the policy has to turn toward a gate it cannot see. Our policy uses a GRU, whose hidden state serves as a memory of past observations. We expect this memory to help the policy through these blind phases. It can keep track of where the drone is relative to the gates from earlier observations and gyroscope measurements, much like dead reckoning. To test this, we replace the GRU in Fig.~\ref{fig:system} with an MLP of nearly the same number of parameters and keep the inputs, the other layers and the training procedure fixed. This MLP has no memory beyond the last three masks and the gyroscope history. At each pass, the MLP also loses the pose of the gate just passed relative to the new target. The GRU can retain this pose, which may be needed for the turn, for example in a U-turn. A second variant, MLP + prev.\ gate, therefore receives this pose as an extra input. Its input is $(\Delta_{p-1}, \Delta_p, \Delta_{p+1})$ instead of the primitive $\mathcal{P}_p = (\Delta_p, \Delta_{p+1})$, where $g_p$ is the current target gate. Appendix~\ref{app:memory} gives the details of both variants.

\begin{figure*}[t]
  \centering
  \includegraphics[width=\textwidth]{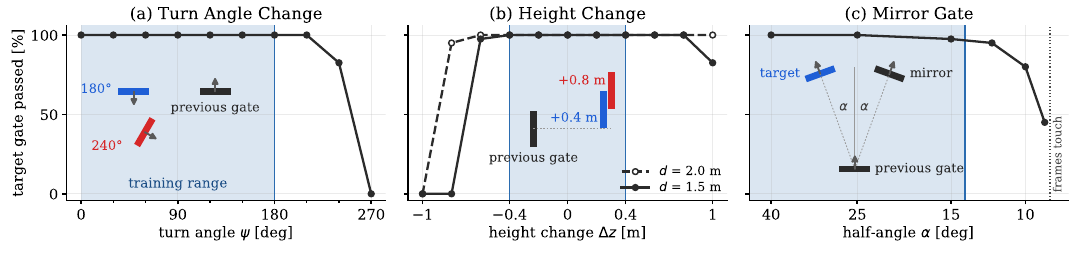}
  \caption{Success rate at and beyond the edge of the training distribution. The placement of the target gate relative to the previous gate is varied, and each point is the fraction of 40 flights that pass the target. The shaded band is the range seen in training. (a)~Turn angle between the two gates, at a gate distance of 2.0\,m. (b)~Height change between the two gates, at gate distances of 1.5\,m and 2.0\,m. (c)~A mirror gate is placed symmetrically to the target about the axis of the previous gate, 2.5\,m away, and the half-angle $\alpha$ between them is reduced; the axis decreases to the right, and the dotted line marks the angle at which the two frames touch.}
  \label{fig:boundary}
\end{figure*}
\begin{table}[H]
  \centering
  \caption{Ablation of the memory: success rate (SR) and mean speed ($\mathrm{m/s}$) in simulation.}
  \label{tab:ablation}
  \footnotesize
  \setlength{\tabcolsep}{2.0pt}
  \begin{tabular}{l cc cc cc cc}
    \toprule
    & \multicolumn{2}{c}{Circle} & \multicolumn{2}{c}{Figure-8} & \multicolumn{2}{c}{Kidney} & \multicolumn{2}{c}{Random} \\
    \cmidrule(lr){2-3} \cmidrule(lr){4-5} \cmidrule(lr){6-7} \cmidrule(lr){8-9}
    Method & SR & Speed & SR & Speed & SR & Speed & SR & Speed \\
    \midrule
    GRU &\textbf{100\%} & \textbf{1.63} & \textbf{100\%} & \textbf{1.68} & \textbf{100\%} & \textbf{1.66} & \textbf{100\%} & \textbf{1.73} \\
    MLP + prev.\ gate & \textbf{100\%} & 1.50 & 91.2\% & 1.45 & \textbf{100\%} & 1.51 & 94.8\% & 1.54 \\
    MLP & \textbf{100\%} & 1.51 & 80.6\% & 1.38 & 99.8\% & 1.44 & 97.0\% & 1.49 \\
    \bottomrule
  \end{tabular}
\end{table}

The memory improves both success and speed. The GRU completes every flight on all four test tracks (Table~\ref{tab:ablation}), while both MLPs fail on some of them and fly 0.1 to 0.3\,m/s slower. The largest drop is on the Figure-8 track, where the MLP passes only 80.6\% of the gates and the MLP + prev.\ gate 91.2\%. The extra input helps on the Figure-8 track but slightly hurts on the Random track, and both variants stay below the GRU on these two tracks, so the previous gate alone does not explain the advantage of the memory.

\textit{What does the memory hold?}
Both MLPs fail most on the Figure-8 track, so we examine its U-turn from gate~3 to gate~4, where no gate is in view for about half a second after the pass (Fig.~\ref{fig:blind_turn}). We ask whether the drone's position can be decoded from the internal state of each network while no gate is in view. We record 600 passes of this turn by our policy and feed the same inputs to all three networks, so that their internal states differ only because of the network. For each network, we fit linear probes that predict the drone's position relative to gate~3 before the pass and relative to gate~4 after it, and test them on flights held out from the fit (Appendix~\ref{app:memory}).

In the flight in Fig.~\ref{fig:blind_turn}, the drone approaches gate~3 with the gate in view (a). About 350\,ms before the pass, while gate~3 is still in view, the policy switches its target to gate~4. The drone then passes gate~3 (b) and turns toward gate~4 with no gate in the image (red path) until the end of the blind phase (c), after which gate~4 is in view (d). The right panel shows the error of each probe over this sequence, averaged over the ten sets. The probe on the GRU hidden state gives the lowest error at every time step, which suggests that this state holds more information about the drone's position than the MLP activations. The gap is largest in the blind phase, where the GRU error grows only from about 2\,cm to 4 to 6\,cm, while the MLP errors rise to 8 to 17\,cm and vary strongly from frame to frame. Once gate~4 is in view, all errors drop, to 3 to 4\,cm for the GRU and 5 to 7\,cm for the MLPs. The drone's position can thus be decoded linearly from the GRU hidden state during the blind phase, more accurately than from the MLP activations. This is consistent with the memory carrying the policy through blind turns, but it does not show that the policy explicitly estimates its position or uses it for control.

\section{Limitations and Boundary of Generalization}
\label{sec:limitations}

\begin{figure}[t]
  \centering
  \includegraphics[width=\columnwidth]{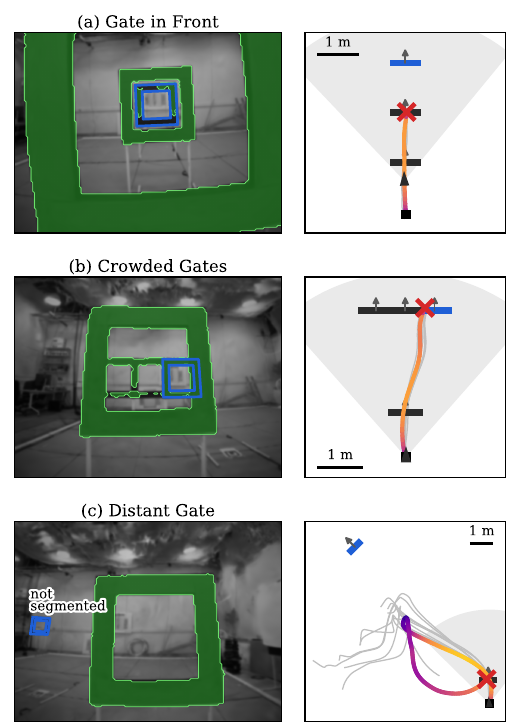}
    \caption{Failure cases in simulation, 10 flights each. Left: onboard view with the mask overlaid. Right: top view with the camera's FOV up to the 4\,m detection range, one representative flight colored by speed and ending at the cross, and the other flights in grey. The target gate is blue in both views. (a)~A later gate stands in front of the target. (b)~Three gates stand side by side. (c)~The next gate is beyond the detection range.}
  \label{fig:failures}
\end{figure}

The previous results show that the TrackMotif framework allows flying unseen tracks, and they also show the effect of memory on this ability. We now explore in simulation where the framework might fail. Failures arise when a segment lies outside the range of the training primitives, or when two situations that call for different actions are indistinguishable to the policy. We first test how far a segment can go past the training range before the policy fails. In each test we change one parameter and keep the others fixed (Fig.~\ref{fig:boundary}). We then give a qualitative analysis of three such failure cases (Fig.~\ref{fig:failures}).

\textit{Beyond the Training Range.} The primitives used in training have a distribution defined by ranges of the relative position and yaw of consecutive gates and of the placement of distractors (Sec.~\ref{sec:training}); the exact ranges are listed in Appendix~\ref{app:ranges}. We push three of these parameters past their range: the turn angle between consecutive gates, their height difference, and the angle that separates the target from a distractor. We run 40 flights for each value, and a flight succeeds if it passes the target gate.

In all three tests, the policy succeeds reliably within the training range and starts to fail only beyond it (Fig.~\ref{fig:boundary}). For the turn angle, the sharpest turn in training is $180^\circ$. The policy still completes every flight at $210^\circ$, but it starts to fail at $240^\circ$ and fails every flight at $270^\circ$. For the height difference, training covers up to $\pm 0.4$\,m, and the policy tolerates up to about twice that, with a larger margin in climbs than in descents and when the two gates are farther apart. We believe this margin arises because, once the target is in view, the policy can correct its height from where the gate appears in the mask. The noise and perturbations in training also help the policy learn this correction, and a more distant gate gives the policy more time to correct the height difference. In the last test, a distractor gate stands next to the target at the same distance from the drone, and we reduce the angle that separates the two. The policy passes the target reliably at every separation seen in training. At smaller separations, it fails more often as the angle shrinks. Both gates look the same in the mask, so the policy can tell them apart only through the gate vector, which points to the target. When the two gates are close, the vector to the target is almost the same as a vector to the distractor would be, and the two gates become indistinguishable to the policy.

\textit{Failure Cases.} Apart from these tests, we also found layouts on which the policy fails consistently. We discuss three of them in Fig.~\ref{fig:failures}, each flown 10 times in simulation.

\textit{a) Gate in Front:} When a later gate of the track stands directly in front of the target, all flights go through that gate instead. Along the same line of sight, the binary mask shows the two gates as nested frames, and we believe these look like a single gate to the policy. The gate queue indicates that the target lies behind, but reaching it would require a detour around the nearer gate and a turn back toward the target. The primitives contain no such maneuver, and the gate queue alone does not produce it.

\textit{b) Crowded Gates:} When gates stand close together and look alike in the mask, the policy cannot tell the target from its neighbors, similar to the mirror-gate test in Fig.~\ref{fig:boundary}(c). The gate queue gives only an approximate direction to the next gate, too coarse to single out the target opening, so most flights clip a frame between the gates.

\textit{c) Distant Gate:} A gate 8\,m away lies beyond both the gate spacing seen in training and the detection range of the segmentation network, so it rarely appears in the mask. The policy then has to fly a long blind stretch guided by the gate vector alone, which is not enough, and no flight reaches the gate. Eight flights lose height and end on the floor, one times out, and one turns back through the first gate. The policy was never trained to fly this far without a gate in view.
\section{Related Work}
\label{sec:related}

\textit{Learning to Fly Unseen Tracks:}
Reinforcement learning has been used to develop quadrotor policies that fly through gates at high speeds~\cite{kaufmann2023champion,song2023reaching,bahnam2026monorace}, in some cases directly from pixels~\cite{geles2024pixels}. Typically these policies are trained and evaluated on a single track. The champion-level systems among them race from a monocular camera by recovering the full state with visual-inertial odometry~\cite{kaufmann2023champion,bahnam2026monorace}. Concurrent work flies a vision-based policy to a single goal image in unseen environments without state estimation, but runs it offboard~\cite{nascivera2026endtoend}. Policies that observe the drone's state and the next gates have been shown to fly unseen tracks when trained on many randomized layouts~\cite{song2021autonomous}, and later work makes this transfer more reliable through curricula over the training environments~\cite{wang2025environment} and by balancing performance on known tracks against generalization~\cite{green2026bridging}. Vision-based policies for unseen tracks still depend on part of the state. Early work passes a waypoint predicted from the image to a planner that relies on state estimation~\cite{loquercio2020deep}. More recent policies either observe attitude and velocity together with images that encode the gate order through brightness~\cite{green2026bridging} or depth images~\cite{yu2025mastering}, or assume that the next gate is always visible~\cite{miao2026falcongym2}.

\textit{Visual Navigation on Nano-Quadrotors:}
Nano-quadrotors have a low-resolution camera and little onboard compute, which limits them to small networks. Within these limits, learned perception has mostly served reactive tasks, such as avoiding obstacles~\cite{palossi2019dronet,lamberti2024simtoreal}, following a person~\cite{palossi2022frontnet} or navigating with a small depth sensor~\cite{kalenberg2024stargate}, where the drone responds only to what it currently sees. Gate navigation asks more of the drone, since it has to pass the gates in a given order and often turn toward a gate it cannot yet see. Existing gate-navigation systems estimate the pose of the gate relative to the drone onboard and fly toward it with classical control~\cite{li2020visual} or with visual servoing, relying on optical-flow odometry when no gate is in view~\cite{scarciglia2025mapfree}.

\textit{Compositional Generalization:}
A policy generalizes compositionally when it handles new combinations of components that it saw only separately during training. Gate tracks have this structure, since the number of layouts grows quickly with the number of gates while the maneuvers between gates come from a small set. Prior work achieves this by composing learned parts. Skill chaining trains skills to end in states from which the next can start~\cite{konidaris2009skill,lee2021adversarial,chen2023sequential} or to succeed on any sequence of subtasks~\cite{jothimurugan2023robust}. Other work recombines learned modules~\cite{mendez2022modular} or combines separately conditioned generative models at inference, so that training covers each factor of a task on its own~\cite{du2024compositional,wang2024poco,mitra2026factored}. In all of these methods, the composition is explicit.

TrackMotif connects these lines of work. Like policies for unseen tracks, it receives the layout of the next gates, but needs no state estimate. It flies within the same onboard budget as prior gate-navigation systems on nano-quadrotors, but with a generalized visual navigation policy. Unlike methods that compose separately trained parts explicitly, this policy is trained only on primitives and composes them implicitly into full tracks.

\section{Conclusion}
\label{sec:conclusion}

We presented TrackMotif, a framework for generalizable visual navigation in which a vision-based policy learns maneuvers on primitives and composes them to fly unseen tracks without any state estimate, within a limited onboard compute budget. TrackMotif on a nano-quadrotor achieves a 100\% success rate on four unseen tracks, over 400 trials in simulation and 40 in real flights, with speeds peaking at 2.8\,m/s. We also showed that the recurrent memory of the policy helps during blind turns, in which no gate is in view. Finally, we probed the limits of the policy in simulation, and found that it tolerates primitives slightly outside the training range before it fails. In future work, we plan to extend the primitives to faster and more aggressive maneuvers, and to explore adaptation to different environments.

\section*{Use of AI}
We used large language models for minor text edits, formatting and software debugging. All technical content, experiments and results are our own, and the authors take full responsibility for the paper.

\clearpage\onecolumn\twocolumn 
\bibliographystyle{plainnat}
\bibliography{references}
\appendices

\section{Primitive Distribution}
\label{app:ranges}

A segment from gate $g_i$ to gate $g_{i+1}$ is described in the frame of $g_i$ by the distance $d$, the bearing $\beta$ of $g_{i+1}$, the yaw change $\psi$ and the height change $\Delta z$. We draw $\psi$ uniformly from its range and set $\beta = \psi/2 + \epsilon$, with $\epsilon$ uniform in $[-\epsilon_{\max}, \epsilon_{\max}]$ and $\beta$ clipped to $\pm 95^\circ$, so that segments resemble arcs. A primitive has two or three flown gates (three with probability 0.7). Two further gates are placed after them but are not flown. They provide valid gate vector inputs up to the last flown gate, since the policy's input at each gate reaches two gates ahead. Table~\ref{tab:levels} lists the four curriculum levels. At level $l$, half of the primitives are drawn from level $l$ and the rest evenly from the levels below; in the level-4 stages the share of level-4 primitives is 75\%.

\begin{table}[h]
  \centering
  \caption{Curriculum levels of the primitive distribution.}
  \label{tab:levels}
  \footnotesize
  \setlength{\tabcolsep}{4pt}
  \begin{tabular}{l cccc}
    \toprule
    & Level 1 & Level 2 & Level 3 & Level 4 \\
    \midrule
    Distance $d$ [m] & 1.5--3.4 & 1.5--3.4 & 1.5--3.4 & 1.5--3.4 \\
    Yaw change $|\psi|$ [deg] & $\le 20$ & $\le 100$ & $\le 135$ & $\le 180$ \\
    Bearing spread $\epsilon_{\max}$ [deg] & 15 & 40 & 40 & 45 \\
    Height change $|\Delta z|$ [m] & 0 & 0 & 0 & $\le 0.4$$^{\dagger}$ \\
    Distractors & 0 & 1 & 1 & 1--2 \\
    Distractor gap [deg] & -- & 60--90 & 40--90 & 20--90 \\
    \bottomrule
    \multicolumn{5}{l}{$^{\dagger}$With probability 0.1 per segment; flat otherwise.}
  \end{tabular}
\end{table}

\textit{Placement rules.} Gate centers lie between 0.6 and 1.6\,m above the floor. Any two gates are at least 1.2\,m apart, and the racing line through consecutive gates has a turn radius of at least 0.6\,m. A distractor is placed as seen from the start or from a flown gate. Its bearing is the bearing of the next target plus or minus the distractor gap, its distance is uniform in 1.5--4.0\,m, its height differs from that gate by at most 0.2\,m, and its yaw is uniform in $[0^\circ, 360^\circ)$. It must be at least 1.2\,m from every gate and at least 0.8\,m from the flown line.

\textit{Initial conditions.} In 35\% of the episodes the drone starts at rest, 1.5--2.0\,m before the first gate, with a lateral offset of up to 0.3\,m, a height offset of up to 0.15\,m and a yaw offset of up to $15^\circ$. In the other episodes it starts in flight, 0.8--1.6\,m before the first gate, at 0.5--1.5\,m/s within $15^\circ$ of the gate direction, with a yaw rate of up to $30^\circ$/s.

\section{Training Details}
\label{app:training}

\textit{Reward.} Table~\ref{tab:reward} gives the weights of the reward in Eq.~(1). The command-change term and the speed term are each capped at $-0.5$ per step. Passing the last flown gate of a primitive gives an additional bonus of 2.0.

\begin{table}[h]
  \centering
  \caption{Reward weights.}
  \label{tab:reward}
  \footnotesize
  \setlength{\tabcolsep}{6pt}
  \begin{tabular}{l l c}
    \toprule
    Symbol & Term & Value \\
    \midrule
    $\lambda_1$ & Progress toward the next gate & 1.0 \\
    $\lambda_2$ & Gate in view & 0.02 \\
    $\lambda_3$ & Command magnitude & 0.01 \\
    $\lambda_4$ & Command change & 0.05 \\
    $\lambda_5$ & Speed above $v_{\max}$ & 0.5 \\
    $\lambda_6$ & Cost per step & 0.02 \\
    $\lambda_7$ & Offset from the gate center & 3.0 \\
    $\lambda_8$ & Collision & 4.0 \\
    $v_{\max}$ & Speed limit & 2.0\,m/s \\
    \bottomrule
  \end{tabular}
\end{table}

\textit{Schedule.} The teacher is trained with PPO for 60 million steps on the level-4 mixture. The vision policy first imitates the teacher with DAgger and is then refined with PPO for 260 million steps: 30 million at level 1, 30 million at level 2, 80 million at level 3 and 120 million at level 4. At the start of each stage, an imitation loss toward the teacher's action is added to the PPO loss, with a weight that decays linearly to zero over the first 30 million steps at level 1 and over the first 10 million steps of each later stage. Table~\ref{tab:hyper} lists the settings.

\begin{table}[h]
  \centering
  \caption{Training settings.}
  \label{tab:hyper}
  \footnotesize
  \setlength{\tabcolsep}{5pt}
  \begin{tabular}{l c c}
    \toprule
    & Teacher & Vision policy \\
    \midrule
    Parallel instances & 2048 & 2048 \\
    Rollout length [steps] & 32 & 64 \\
    Discount $\gamma$ & 0.995 & 0.995 \\
    GAE $\lambda$ & 0.95 & 0.95 \\
    Epochs per update & 5 & 4 \\
    Learning rate & $3\!\times\!10^{-4} \rightarrow 3\!\times\!10^{-5}$ & $1\!\times\!10^{-4} \rightarrow 1\!\times\!10^{-5}$ \\
    Steps & 60\,M & 260\,M \\
    \midrule
    \multicolumn{3}{l}{\emph{DAgger}: 20 rounds, sequences of 64 steps, learning rate $5\!\times\!10^{-4}$} \\
    \bottomrule
  \end{tabular}
\end{table}

\section{Gate Switch}
\label{app:switch}

The switch head is trained with a binary cross-entropy loss on frames from level-4 primitives. A frame is labeled positive when the drone is within a window before the plane of the target gate. The length of this window is drawn per episode from 0.35--0.65\,m, and during policy training the gate queue advances at the same distance. Onboard, the switch dequeues the current gate when its output exceeds $\tau = 0.7$. It then stays inactive for 0.5\,s and until its output has remained below 0.2 for three frames, so that each gate is dequeued only once.

\section{Memory Ablation and Probes}
\label{app:memory}
\textit{MLP variants.} The MLP replaces the GRU in Fig.~\ref{fig:system} with an MLP of nearly the same number of parameters and keeps the inputs, the other layers and the training procedure fixed. Once the drone passes $g_p$, the input of the policy becomes $\mathcal{P}_{p+1} = (\Delta_{p+1}, \Delta_{p+2})$, which no longer contains $\Delta_p$, the relative pose between the gate just passed and the new target $g_{p+1}$. The GRU can retain this pose in its hidden state, but the MLP loses it at the pass. The MLP + prev.\ gate variant therefore receives $(\Delta_{p-1}, \Delta_p, \Delta_{p+1})$, with the relative pose between the previous gate and the target as an extra input. Before the first gate, $\Delta_{p-1}$ is the pose of the first gate relative to the starting pose of the drone. Both variants are trained under the same conditions as our policy.

\textit{Probe data.} We record 600 passes of the U-turn from gate~3 to gate~4 of the Figure-8 track by our policy, across ten sets of evaluation flights in both directions of the track with different noise and disturbances. We feed the same recorded inputs to the two MLP variants, so that the GRU hidden state and the MLP activations differ only because of the network.

\textit{Probes.} For each network, we fit two linear probes by ridge regression from its internal state, the GRU hidden state or the activations of the corresponding MLP layer, to the drone's position in the drone's heading frame. The first probe estimates the position relative to gate~3 over the last second before the pass, and the second the position relative to gate~4 over the first second after it. We fit the probes on the flights of nine sets and test them on the flights of the remaining set, for each of the ten sets. Fig.~\ref{fig:blind_turn} shows the mean test error over the ten sets and its range.

\end{document}